\documentclass[11pt,a4paper]{article}

\usepackage[a4paper,margin=24mm]{geometry}
\usepackage[T1]{fontenc}
\usepackage{mathptmx}
\usepackage{microtype}
\usepackage{amsmath,amssymb}
\usepackage{graphicx}
\usepackage{booktabs}
\usepackage{multirow}
\usepackage{xcolor}
\usepackage{tikz}
\usetikzlibrary{arrows.meta,positioning}
\usepackage[font=small,labelfont=bf,skip=4pt]{caption}
\usepackage[compact]{titlesec}
\usepackage{enumitem}

\usepackage[colorlinks=true,linkcolor=blue!50!black,citecolor=blue!50!black,urlcolor=blue!50!black]{hyperref}
\usepackage[nameinlink]{cleveref}

\titleformat{\section}{\normalfont\large\bfseries}{\thesection}{0.6em}{}
\titleformat{\subsection}{\normalfont\normalsize\bfseries}{\thesubsection}{0.6em}{}
\titlespacing*{\section}{0pt}{1.6ex plus .4ex}{0.8ex}
\titlespacing*{\subsection}{0pt}{1.2ex plus .3ex}{0.5ex}
\setlist{nosep,leftmargin=1.4em}
\newcommand{\ms}{\,m/s}
\newcommand{\rads}{\,rad/s}
\newcommand{\Nm}{\,N\,m}

\crefname{figure}{Fig.}{Figs.}
\crefname{table}{Table}{Tables}
\crefname{section}{Sec.}{Secs.}

\author{
\begin{tabular}{c c c c}
Dr Gaurav Bhardwaj\\
PaiByTwo Private Limited\\
grv09bh@gmail.com
\end{tabular}}

\title{\Large\bfseries Learning to Walk from CAD: PPO-Based Locomotion Control\\ for the PaiByTwo Biped}

\begin{document}
\maketitle

\begin{abstract}
We present a pipeline that turns a mechanical CAD assembly of a 1.32\,m bipedal robot directly into a learned walking controller. The single-file STL of the PaiByTwo biped is segmented into rigid links, and the servo pivot axes are located from the U-bracket geometry. The result is a MuJoCo model with five actuated joints per leg: hip yaw, hip pitch, knee, ankle pitch and ankle roll. A velocity-command-conditioned walking policy is then trained with Proximal Policy Optimization (PPO) in MuJoCo MJX, which simulates 8192 robots in parallel on one NVIDIA H100 GPU. The policy runs at 50\,Hz and outputs joint position targets around a crouched nominal stance; these are tracked by simulated servo PD loops at 250\,Hz. Its reward combines exponential velocity tracking, a phase-locked alternating foot-contact term driven by a 0.7\,s gait clock, a foot air-time term and posture, effort and smoothness penalties. Training for 150\,M environment steps took 10.4\,min at about 370\,000 steps per second. In simulation the policy walks at 0.41\ms{} against a 0.4\ms{} command (RMS speed error 0.025\ms) with a 0.70\,s stride and 12\,\% double support, using at most 23\Nm{} of joint torque. It follows a mixed course of forward, turning, lateral and backward commands, and stays upright through three 0.5\ms{} pushes, recovering commanded speed within 0.8\,s after a sagittal push and 1.4\,s after a leftward push. The trained network is exported to a dependency-free NumPy implementation, numerically identical to the training graph, for deployment on an NVIDIA Jetson Orin.
\end{abstract}

\noindent\textbf{Keywords:} bipedal locomotion, deep reinforcement learning, PPO, MuJoCo MJX, GPU-parallel simulation, CAD-to-simulation, agricultural robotics.

\smallskip
\noindent\textbf{Intellectual property.} The robot design described in this paper is owned by PaiByTwo Private Limited. It is protected by Indian design registration No.~403752-001, and by the Indian patent application \emph{An Autonomous Bipedal Agricultural Robot} (application No.~202411000755, inventor Dr Gaurav Bhardwaj, published 11~July~2025)~\cite{bhardwaj2025}.

\section{Introduction}

Legged robots can reach terrain that wheels cannot: furrowed fields, raised beds and the narrow rows of vegetable crops. PaiByTwo is developing a human-scale biped as an agricultural robot (agrobot) for these settings, together with in-house servo actuators. A walking controller that is robust to pushes, uneven contact and model error is the first requirement for such a machine.

Classical biped control relies on the zero-moment point (ZMP) and the linear inverted pendulum model (LIPM), combined with preview control and inverse kinematics~\cite{vukobratovic2004,kajita2001,kajita2003}. These methods are well understood, but they assume flat, known ground and accurate tracking of planned joint trajectories. Recovering from disturbances outside the planner's model is hard. Deep reinforcement learning (RL) instead learns a feedback policy directly from simulated experience, and has produced robust gaits on quadrupeds and bipeds such as ANYmal, Cassie and full humanoids~\cite{hwangbo2019,siekmann2021,li2021,radosavovic2024}.

Two practical barriers remain for a small team with a new robot. First, RL needs an accurate articulated simulation model, but early-stage hardware often exists only as a mechanical CAD export with no joint, mass or actuator data. Second, training a biped policy traditionally needs hours to days of CPU simulation. GPU-native simulators now run thousands of robots in parallel on one accelerator, cutting training to minutes~\cite{rudin2022,freeman2021,zakka2025}.

\begin{figure}[!htbp]
\centering
\begin{tikzpicture}[
  box/.style={draw=black!55, rounded corners=2pt, align=center, minimum width=3.4cm, minimum height=1.05cm, font=\footnotesize, inner sep=2pt},
  hl/.style={box, draw=blue!60!black, fill=blue!8, line width=0.8pt},
  arr/.style={-{Stealth[length=4pt]}, draw=black!55}]
\node[box] (cad) {\textbf{CAD assembly}\\STL, mm};
\node[box, right=0.7cm of cad] (seg) {\textbf{Segment, find pivots}\\11 links, 5 joints/leg};
\node[box, right=0.7cm of seg] (mod) {\textbf{MuJoCo models}\\training + rendering};
\node[box, below=0.55cm of mod] (trn) {\textbf{GPU training}\\8192 MJX robots + PPO};
\node[hl, below=0.55cm of seg] (pol) {\textbf{Walking policy}\\41 in $\to$ 10 targets, 50\,Hz};
\node[box, below=0.55cm of cad] (ev) {\textbf{Evaluation}\\PNG, MP4, CSV};
\node[box, below=0.5cm of pol] (exp) {\textbf{NumPy export}\\Jetson Orin};
\draw[arr] (cad) -- (seg); \draw[arr] (seg) -- (mod); \draw[arr] (mod) -- (trn);
\draw[arr] (trn) -- (pol); \draw[arr] (pol) -- (ev); \draw[arr] (pol) -- (exp);
\end{tikzpicture}
\caption{Pipeline overview. The CAD mesh becomes two MuJoCo models; the training model drives PPO on the GPU, and the resulting policy is both evaluated and exported for the robot.}
\label{fig:pipeline}
\end{figure}
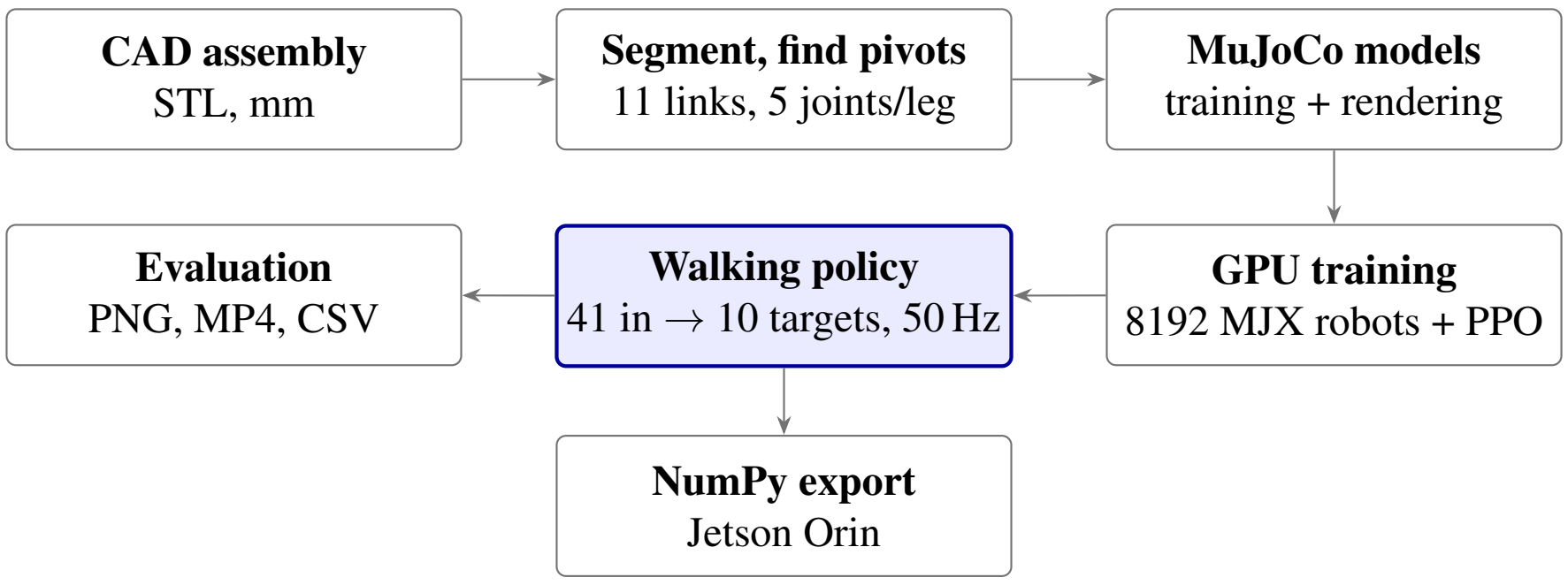

This paper describes an end-to-end pipeline that addresses both barriers for the PaiByTwo biped (\cref{fig:pipeline}). Our contributions are:
\begin{enumerate}
  \item \textbf{CAD-to-simulation extraction.} A procedure that segments a single-mesh STL assembly into rigid links, locates servo pivot axes from the bracket geometry and generates a MuJoCo model, with a mesh-free variant for GPU training and a mesh-rich variant for rendering.
  \item \textbf{A command-conditioned locomotion policy.} A PPO formulation with a gait-clock contact reward, trained in MuJoCo MJX on one NVIDIA H100 in 10.4\,min, that tracks forward, lateral and yaw-rate commands and rejects pushes.
  \item \textbf{A reproducible evaluation suite.} Four scripted scenarios with quantitative metrics, plots, data logs and rendered videos, all produced automatically from one notebook.
  \item \textbf{A deployable export.} A NumPy-only policy implementation for the robot's Jetson Orin computer, verified against the training network.
\end{enumerate}

\section{Related Work}

\textbf{Model-based biped walking.} The ZMP criterion~\cite{vukobratovic2004} states that a flat-footed robot stays upright while the ground reaction's centre of pressure remains inside the support polygon. Kajita et al.\ reduced the robot to a 3D linear inverted pendulum~\cite{kajita2001} and generated ZMP-feasible centre-of-mass trajectories by preview control~\cite{kajita2003}. Combined with analytical leg inverse kinematics, this remains the standard approach for position-controlled servo humanoids. Its weakness is robustness: disturbances must be absorbed by separate stabilisers. Raibert's hopping controllers~\cite{raibert1986} showed earlier that simple feedback laws on foot placement can balance dynamic gaits.

\textbf{Deep RL for legged locomotion.} Hwangbo et al.\ trained ANYmal policies in simulation and transferred them to hardware using a learned actuator model~\cite{hwangbo2019}. Peng et al.~\cite{peng2018} and Tobin et al.~\cite{tobin2017} showed that randomising dynamics and observations during training closes much of the sim-to-real gap. For bipeds, Li et al.~\cite{li2021} and Siekmann et al.~\cite{siekmann2021} trained Cassie to walk and run; Siekmann et al.\ composed rewards from periodic phase-dependent contact and force terms. Our contact reward follows this idea in a simpler form. Radosavovic et al.~\cite{radosavovic2024} deployed a transformer policy on a full-size humanoid, and Haarnoja et al.~\cite{haarnoja2024} trained agile soccer skills for a small servo humanoid.

\textbf{GPU-parallel simulation.} Isaac Gym~\cite{makoviychuk2021} and Brax~\cite{freeman2021} moved rigid-body simulation onto the accelerator, so thousands of environments step in lockstep without host transfers. Rudin et al.~\cite{rudin2022} trained quadruped walking in minutes this way. MuJoCo~\cite{todorov2012} gained a JAX port, MJX, which with Brax PPO forms the basis of MuJoCo Playground~\cite{zakka2025}. We build on MJX and Brax PPO~\cite{schulman2017,schulman2016,freeman2021}.

\textbf{Gap addressed.} Published pipelines start from a hand-written URDF or MJCF with known inertias and actuator limits. We start from a mechanical STL with none of this information, and show that a usable training model can be extracted from it automatically.

\section{Robot Platform and CAD-to-Simulation Model}

The PaiByTwo biped is 1.32\,m tall. Each leg has five servo modules, and two arms and a head are mounted on the torso. The design is owned by PaiByTwo Private Limited and protected by Indian design registration No.~403752-001 and Indian patent application No.~202411000755, \emph{An Autonomous Bipedal Agricultural Robot}, published 11~July~2025~\cite{bhardwaj2025}. The only input to the pipeline is one STL triangle mesh in millimetres, Z up, with the robot facing $-Y$. It contains no joint definitions, masses or material data.

\subsection{Segmentation into links}
The mesh is split into connected components, each corresponding to one CAD part. Two small brackets lying outside the robot's envelope are discarded. Each remaining part is assigned to a link by the position of its bounding-box centre: parts above the pelvis plate belong to the torso, and leg parts are assigned to the left or right leg by lateral position and to a link by height bands between consecutive joint pivots.

Joint pivots were found from a repeated actuator pattern in the CAD: a servo body, an output horn and a U-bracket whose two side plates straddle the servo. The pivot axis is normal to the side plates and passes through their centre. A bracket with plates on the robot's left and right is a pitch joint; one with plates in front and behind is a roll joint; a servo lying flat under the pelvis is a yaw joint. This identified five joints per leg in the order hip yaw $\to$ hip pitch $\to$ knee $\to$ ankle pitch $\to$ ankle roll. The CAD has no hip-roll actuator.

CAD points (mm) are mapped to the robot frame (m; $x$ forward, $y$ left, $z$ up, sole at $z=0$) by
\begin{equation}
\mathbf{p} = \tfrac{1}{1000}\left(-(y^{\mathrm{cad}}-33),\; x^{\mathrm{cad}}-114,\; z^{\mathrm{cad}}+717\right),
\end{equation}
and each link's vertices are expressed in a body frame whose origin is the parent joint's pivot.

\subsection{Kinematics, actuators and mass}
\Cref{tab:kin,tab:joints,tab:mass} list the extracted kinematics, the actuator model and the assumed mass distribution. Each joint is driven by a position actuator modelling a servo's internal PD loop, with 0.02\,kg\,m$^2$ armature and 0.1\Nm{} friction loss. Positive hip pitch swings the leg backward and positive knee angle bends the knee. Because an STL carries no material information, link masses are assumed (18.6\,kg in total); each link's centre of mass and inertia tensor are computed from the convex hull of its mesh, scaled to the assigned mass.

\begin{table}[!htbp]
\centering\small
\caption{Kinematic dimensions extracted from the CAD.}
\label{tab:kin}
\begin{tabular}{lr}
\toprule
Quantity & Value \\
\midrule
Overall height & 1.32\,m \\
Hip yaw axis height (straight legs) & 0.737\,m \\
Lateral hip spacing & 0.159\,m \\
Hip yaw $\to$ hip pitch & 0.081\,m \\
Thigh (hip pitch $\to$ knee) & 0.230\,m \\
Shank (knee $\to$ ankle pitch) & 0.276\,m \\
Ankle pitch $\to$ ankle roll & 0.097\,m \\
Ankle roll axis above sole & 0.053\,m \\
Foot length $\times$ width & $0.225\times0.100$\,m \\
\bottomrule
\end{tabular}
\end{table}

\begin{table}[!htbp]
\centering\small
\caption{Joints and actuator model (torque limits and gains are design assumptions pending actuator characterisation).}
\label{tab:joints}
\begin{tabular}{lccccc}
\toprule
Joint & Axis & Range (rad) & $k_p$ & $\tau_{\max}$ (N\,m) & Damp. \\
\midrule
Hip yaw & $z$ & $-0.6\ldots0.6$ & 60 & 40 & 2.0 \\
Hip pitch & $y$ & $-1.6\ldots0.8$ & 100 & 60 & 2.0 \\
Knee & $y$ & $0\ldots2.0$ & 100 & 60 & 2.0 \\
Ankle pitch & $y$ & $-0.9\ldots0.9$ & 60 & 40 & 1.5 \\
Ankle roll & $x$ & $-0.4\ldots0.4$ & 40 & 30 & 1.5 \\
\bottomrule
\end{tabular}
\end{table}

\begin{table}[!htbp]
\centering\small
\caption{Assumed link masses (total 18.6\,kg).}
\label{tab:mass}
\begin{tabular}{lrl}
\toprule
Link & Mass (kg) & Contents \\
\midrule
Torso & 10.00 & Pelvis, chest, arms, head, electronics \\
Hip ($\times2$) & 0.35 & Hip-pitch servo module \\
Thigh ($\times2$) & 1.50 & Thigh shell, knee servo \\
Shank ($\times2$) & 1.30 & Shank shell, ankle-pitch servo \\
Ankle ($\times2$) & 0.35 & Ankle-roll servo module \\
Foot ($\times2$) & 0.80 & Foot plate, roll bracket \\
\bottomrule
\end{tabular}
\end{table}

\subsection{Contact and simulation settings}
\begin{figure}[!htbp]
\centering
\includegraphics[width=0.95\textwidth]{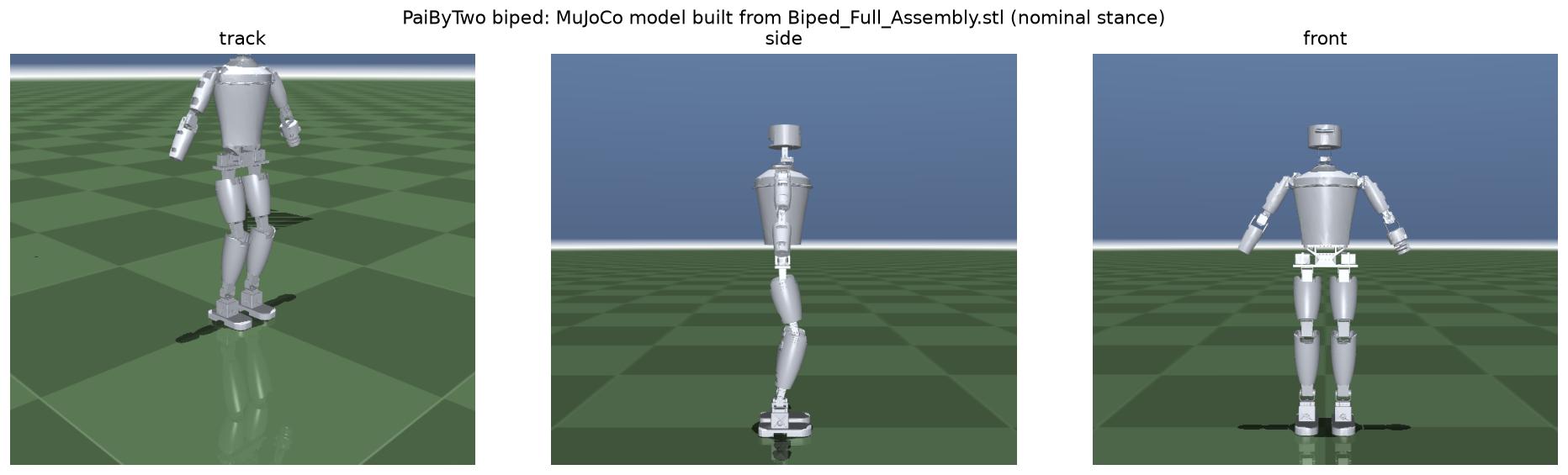}
\caption{The MuJoCo model built from the STL in its nominal stance, from the tracking, side and front cameras.}
\label{fig:model}
\end{figure}

For GPU efficiency, contact is limited to the floor and four spheres (radius 10\,mm) at the corners of each sole, giving at most eight contact points, with friction 1.0. Self-collision is disabled. The physics step is 4\,ms with semi-implicit Euler integration and four solver iterations. Two MJCF files are generated with identical kinematics and inertias: a primitives-only model for training, and a rendering model that adds the decimated CAD meshes as massless, non-colliding visual geometry (\cref{fig:model}). As a sanity check, the robot held its nominal stance with zero policy action: over 2\,s the torso settled from 0.722\,m to 0.718\,m with peak joint torque 4.2\Nm.

\section{Reinforcement Learning Formulation}

Walking is posed as a partially observed Markov decision process. Every 20\,ms (50\,Hz) the policy $\pi_\theta$ receives an observation $\mathbf{o}_t$ and outputs an action $\mathbf{a}_t\in[-1,1]^{10}$. The simulator then advances five 4\,ms physics steps with the resulting joint targets held fixed.

\subsection{Observations}
The policy sees only quantities available on the real robot from an IMU, joint encoders and its own state; it does not see base linear velocity or torso height (\cref{tab:obs}). Noise is applied to the scaled values, and observations are standardised online by a running mean and standard deviation saved with the policy.

\begin{table}[!htbp]
\centering\small
\caption{Policy observation (41 dimensions).}
\label{tab:obs}
\begin{tabular}{lccc}
\toprule
Component & Dim & Scale & Noise $\pm$ \\
\midrule
Body angular velocity (gyro) & 3 & 0.25 & 0.05 \\
Gravity direction, body frame & 3 & 1 & 0.03 \\
Command $(v^x, v^y, \omega^z)$ & 3 & (2, 2, 0.5) & 0 \\
Joint positions $\mathbf{q}-\mathbf{q}_0$ & 10 & 1 & 0.01 \\
Joint velocities & 10 & 0.05 & 0.05 \\
Previous action & 10 & 1 & 0 \\
Gait clock $(\sin2\pi\phi,\cos2\pi\phi)$ & 2 & 1 & 0 \\
\bottomrule
\end{tabular}
\end{table}

\subsection{Actions}
The action is a residual around the nominal crouched stance $\mathbf{q}_0$ (hip pitch $-0.25$\,rad, knee $0.50$\,rad, ankle pitch $-0.25$\,rad, yaw and roll 0):
\begin{equation}
\mathbf{q}^{\mathrm{target}}_t = \operatorname{clip}\left(\mathbf{q}_0 + 0.35\,\mathbf{a}_t,\; \mathbf{q}_{\min},\; \mathbf{q}_{\max}\right).
\end{equation}
Position targets suit the PD-controlled servos of the real robot, and the crouch keeps the knees away from full extension, giving a standing torso height of 0.722\,m.

\subsection{Commands, gait clock and episodes}
Commands $\mathbf{c}=(v^x,v^y,\omega^z)$ are drawn uniformly from $[-0.3,0.6]$\ms, $[-0.25,0.25]$\ms{} and $[-0.6,0.6]$\rads. Components smaller than 0.05 are set to zero, and 10\,\% of draws are a stand-still command. A new command is drawn every 4\,s. The gait phase $\phi\in[0,1)$ advances by $\Delta t/0.7$\,s per step; the left foot is expected in stance for $\phi<0.5$ and the right for $\phi\ge0.5$, and both feet when $\mathbf{c}=0$. A foot is in contact when its lowest sole sphere is within 4\,mm of the ground. Episodes last 1000 steps (20\,s) and end early if the torso drops below 0.45\,m or tilts beyond about $53^\circ$. At reset, heading is uniform in $[-\pi,\pi)$ and joint angles are perturbed by up to $\pm0.05$\,rad.

\subsection{Reward}
The per-step reward is a weighted sum of terms, scaled by $\Delta t=0.02$\,s and clipped below at $-1$:
\begin{equation}
r_t = \max\Big(-1,\; \Delta t \textstyle\sum_i w_i\, r_{i,t}\Big).
\end{equation}
Velocity tracking uses exponential kernels on the body-frame error,
\begin{equation}
r_{\mathrm{lin}} = e^{-\lVert \mathbf{c}_{xy}-\mathbf{v}_{xy}\rVert^2/0.25}, \qquad r_{\mathrm{ang}} = e^{-(c_{\omega}-\omega_z)^2/0.25}.
\end{equation}
\Cref{tab:reward} lists all terms. The gait-contact and air-time terms impose an alternating stepping rhythm without a reference trajectory, following the periodic reward idea of~\cite{siekmann2021}. The posture term discourages splayed feet and constant ankle tilt, which the policy might otherwise use to widen its base since the robot has no hip roll.

\begin{table}[!htbp]
\centering\small
\caption{Reward terms and weights.}
\label{tab:reward}
\setlength{\tabcolsep}{3pt}
\begin{tabular}{llr}
\toprule
Term & Definition & $w_i$ \\
\midrule
Linear vel.\ tracking & $r_{\mathrm{lin}}$ & $+1.5$ \\
Yaw-rate tracking & $r_{\mathrm{ang}}$ & $+0.8$ \\
Alive & 1 per step & $+0.5$ \\
Gait contact & fraction of feet matching clock & $+0.6$ \\
Foot air time & $\sum(t_{\mathrm{air}}-0.3)$ at touchdown & $+1.0$ \\
Vertical velocity & $v_z^2$ & $-2.0$ \\
Roll/pitch rate & $\omega_x^2+\omega_y^2$ & $-0.05$ \\
Orientation & $g_x^2+g_y^2$ & $-5.0$ \\
Torso height & $(z-0.712)^2$ & $-20$ \\
Joint torque & $\lVert\boldsymbol\tau\rVert^2$ & $-2\!\times\!10^{-4}$ \\
Action rate & $\lVert\mathbf{a}_t-\mathbf{a}_{t-1}\rVert^2$ & $-0.01$ \\
Foot slip & $\sum \text{contact}\cdot\lVert\mathbf{v}^{\mathrm{foot}}_{xy}\rVert^2$ & $-0.25$ \\
Posture & $\sum(q-q_0)^2$, yaw \& roll & $-0.3$ \\
Stand still & $\sum|q-q_0|$ when $\mathbf{c}=0$ & $-0.5$ \\
Termination & 1 on a fall & $-50$ \\
\bottomrule
\end{tabular}
\end{table}

\subsection{Robustness measures}
During training each robot receives a horizontal velocity impulse drawn uniformly from $\pm0.6$\ms{} per axis once every 4\,s. With observation noise and random initial headings, this produces a policy that reacts to disturbances rather than replaying one motion. Friction, mass, motor-strength and latency randomisation are not yet included (\cref{sec:discussion}).

\section{Training Setup}

The policy is trained with PPO~\cite{schulman2017} and generalised advantage estimation~\cite{schulman2016}, using the Brax implementation~\cite{freeman2021} over MuJoCo MJX. Simulation, rollout collection, advantage computation and gradient updates are compiled with JAX and run on the GPU. The actor and critic are separate MLPs with hidden layers of 512, 256 and 128 units and SiLU activations; the actor outputs the mean of a tanh-squashed Gaussian with a learned standard deviation, and the deterministic action $\tanh(\mu)$ is used at deployment. \Cref{tab:ppo} lists the hyperparameters.

Training ran on one NVIDIA H100 80GB HBM3 with JAX 0.11.2 (CUDA 12), MuJoCo/MJX 4.1.0 and Brax 0.14.2. It took 10.4\,min of wall-clock time, of which the first 46\,s were JIT compilation and the initial evaluation. Mean training throughput was 369\,000 environment steps per second (peak 390\,000).

\begin{table}[!htbp]
\centering\small
\caption{PPO hyperparameters.}
\label{tab:ppo}
\begin{tabular}{lr}
\toprule
Hyperparameter & Value \\
\midrule
Environment steps & $150\times10^6$ ($152.4\times10^6$ run) \\
Parallel environments & 8192 \\
Unroll length & 20 \\
Steps per iteration & 163\,840 \\
Minibatches $\times$ epochs & $32\times4$ \\
Optimiser, learning rate & Adam, $3\times10^{-4}$ \\
Discount $\gamma$, GAE $\lambda$ & 0.97, 0.95 \\
Clip $\epsilon$ / entropy coef. & 0.2 / $5\times10^{-3}$ \\
Gradient-norm clip & 1.0 \\
Evaluations & 16, on 128 envs \\
\bottomrule
\end{tabular}
\end{table}

\section{Evaluation Protocol}

The trained policy is evaluated with its deterministic action, without observation noise or random pushes, starting from a forward heading, in four scenarios (\cref{tab:scen}). Every step's joint states, torques, torso states, commands and foot contacts are logged. Tracking errors are RMS errors between command and measured body velocity, excluding the first 1\,s and the 1\,s after each command change. The mechanical cost of transport is
\begin{equation}
\mathrm{CoT} = \frac{\sum_t \sum_j |\tau_{j,t}\,\dot q_{j,t}|\,\Delta t}{m\,g\,d},
\end{equation}
with $m=18.6$\,kg and $d$ the distance travelled. Push recovery time is the time until the 0.5\,s moving averages of $v^x$ and $v^y$ both stay within 0.1\ms{} of the command for 0.5\,s.

\begin{table}[!htbp]
\centering\small
\caption{Evaluation scenarios.}
\label{tab:scen}
\begin{tabular}{p{2.6cm}p{1cm}p{10.5cm}}
\toprule
Scenario & Dur. & Command / disturbance \\
\midrule
Walk forward & 12\,s & $v^x=0.4$\ms \\
Command course & 18\,s & stand $\to$ $v^x$ 0.5 $\to$ $v^x$ 0.3 with $\omega^z$ 0.5 $\to$ $v^y$ 0.2 $\to$ $v^x$ $-0.25$ $\to$ stand (segment boundaries at 2, 6, 9, 12, 15\,s) \\
Push recovery & 12\,s & $v^x=0.3$\ms; impulses $+0.5$\ms{} lateral at 3\,s, $-0.5$\ms{} sagittal at 6\,s, $-0.5$\ms{} lateral at 9\,s \\
Standing & 8\,s & $\mathbf{c}=0$ \\
\bottomrule
\end{tabular}
\end{table}

\section{Results}

The trained policy completes all four scenarios without falling, walking at 0.41\ms{} against a 0.4\ms{} command with an RMS speed error of 0.025\ms. \Cref{tab:results} summarises the main metrics.

\begin{table}[!htbp]
\centering\small
\caption{Evaluation metrics per scenario. Tracking errors exclude the first 1\,s and the 1\,s after each command change. Tilt peaks are read from \cref{fig:height}, excluding the first 0.5\,s. Command-course and push-recovery CoT include standing, turning and push energy.}
\label{tab:results}
\begin{tabular}{lcccc}
\toprule
Metric & Walk forward & Command course & Push recovery & Standing \\
\midrule
Survived / duration (s) & 12.0 / 12 & 18.0 / 18 & 12.0 / 12 & 8.0 / 8 \\
Mean $v^x$ (m/s) & 0.406 & 0.119 & 0.285 & 0.003 \\
Distance (m) & 4.87 & 1.88 & 3.38 & 0.02 \\
RMS $v^x$ error (m/s) & 0.025 & 0.042 & 0.083 & 0.015 \\
RMS $v^y$ error (m/s) & 0.070 & 0.083 & 0.173 & 0.034 \\
RMS $\omega^z$ error (rad/s) & 0.051 & 0.092 & 0.125 & 0.016 \\
Stride period (s) & 0.700 & 0.697 & 0.701 & -- \\
Duty factor, left / right & 0.57 / 0.55 & 0.68 / 0.66 & 0.55 / 0.59 & 1.00 / 1.00 \\
Double-support fraction & 0.12 & 0.35 & 0.14 & 1.00 \\
Torso height range (m) & 0.714--0.726 & 0.710--0.746 & 0.713--0.743 & 0.719--0.722 \\
Peak torso tilt ($^\circ$) & $\approx$4.3 & $\approx$9.6 & $\approx$10.7 & $\approx$1.1 \\
Peak joint torque (N\,m) & 23.0 & 32.3 & 29.5 & 10.6 \\
Mean total mechanical power (W) & 40.0 & 37.0 & 49.6 & 1.1 \\
Mechanical CoT & 0.54 & 1.94 & 0.96 & -- \\
\bottomrule
\end{tabular}
\end{table}

\subsection{Learning progress}
\begin{figure}[!htbp]
\centering
\includegraphics[width=0.95\textwidth]{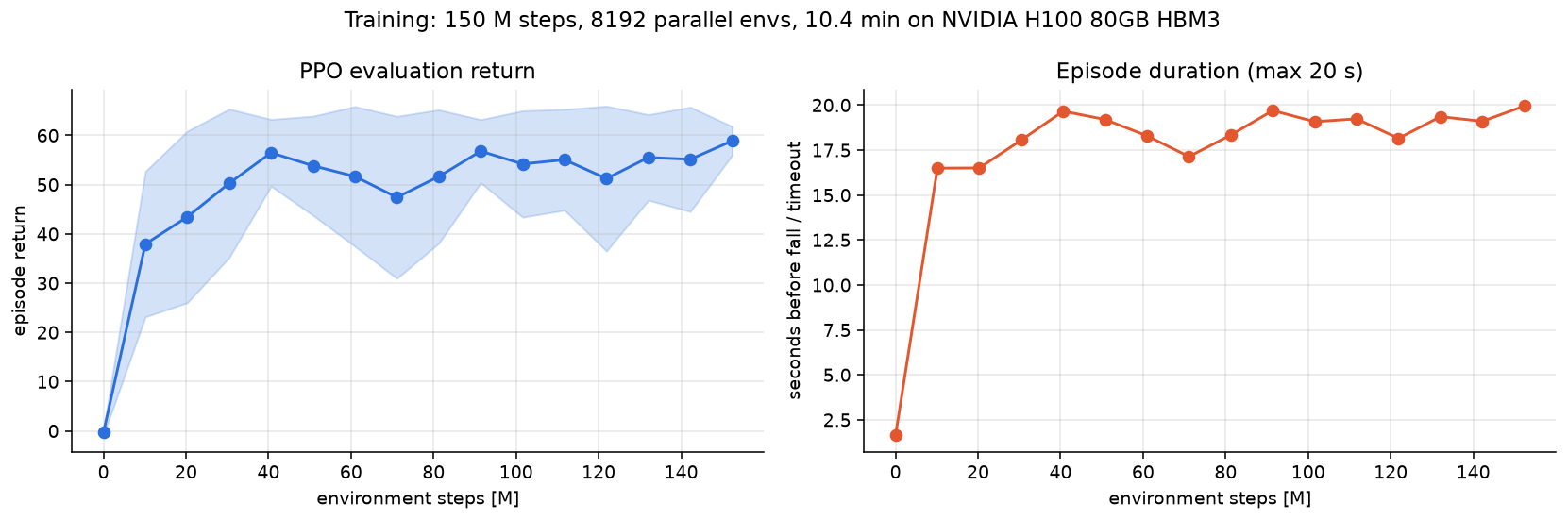}
\caption{Training on one H100. Left: evaluation return ($\pm$ one standard deviation). Right: mean episode duration (limit 20\,s).}
\label{fig:train}
\end{figure}

Learning was fast. Evaluation return rose from $-0.3$ for the untrained policy to 37.9 after 10\,M steps and 56.5 after 41\,M steps, then fluctuated between 47 and 57 before ending at $58.9\pm2.9$ (\cref{fig:train}). Mean episode duration jumped from 1.6\,s to 16.5\,s within the first 10\,M steps, reached 19.7\,s at 41\,M steps, and was 19.95\,s of the 20\,s limit at the end.

\begin{figure}[!htbp]
\centering
\includegraphics[width=0.9\textwidth]{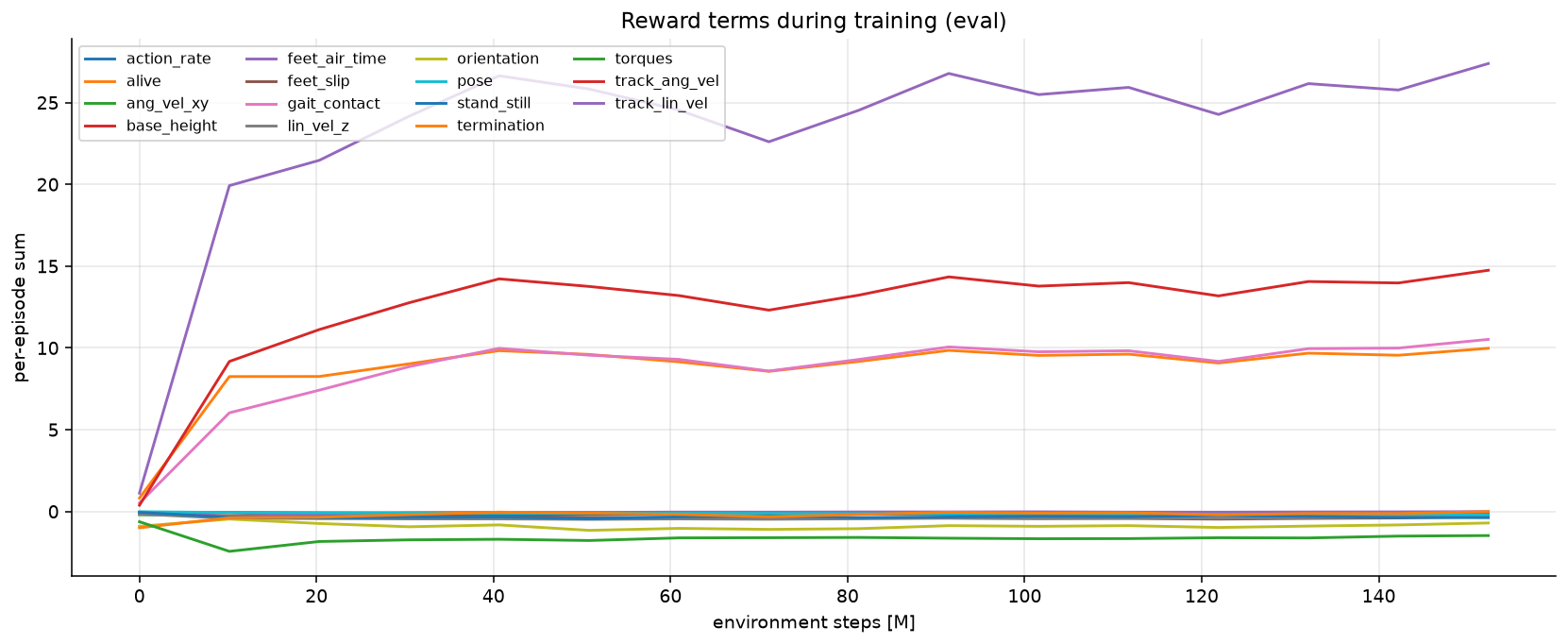}
\caption{Per-episode sum of each reward term during training.}
\label{fig:terms}
\end{figure}

The reward terms (\cref{fig:terms}) show the order of learning: survival and velocity tracking rise first, gait contact climbs more slowly (6.0 at 10\,M steps, 10.5 at the end), and the termination penalty falls from $-1.0$ to $-0.008$ per episode. At the end, linear-velocity tracking contributes 27.4, yaw-rate tracking 14.7 and gait contact 10.5 per episode, while torque ($-1.5$) and orientation ($-0.7$) are the largest penalties. The air-time term settles near zero ($-0.01$) because the learned swing lasts about 0.3\,s, which is the term's threshold.

\subsection{Command following}
\begin{figure}[!htbp]
\centering
\includegraphics[width=0.9\textwidth]{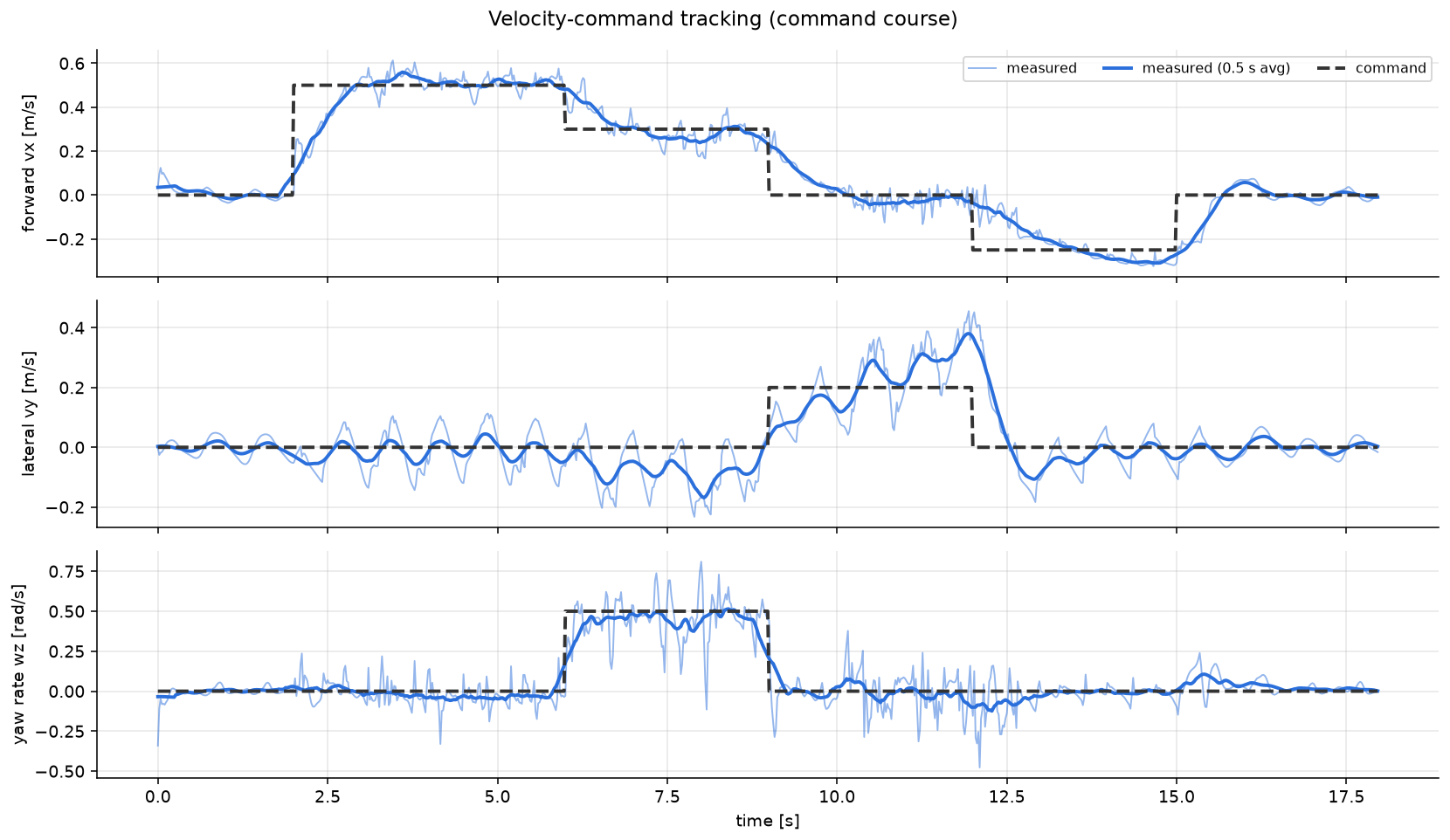}
\caption{Commanded (dashed) and measured body velocities on the command course.}
\label{fig:track}
\end{figure}

\begin{figure}[!htbp]
\centering
\includegraphics[width=0.75\textwidth]{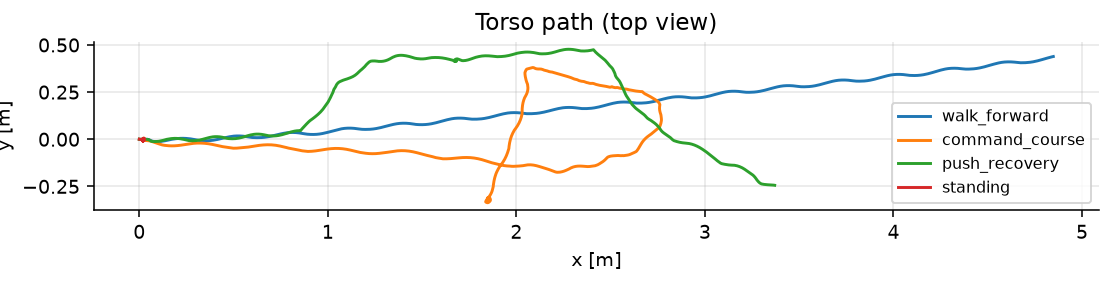}
\caption{Torso paths of the four scenarios, top view.}
\label{fig:xy}
\end{figure}

The policy follows all six segments of the command course (\cref{fig:track}, \cref{tab:course}). Forward and backward speeds are tracked within 0.02\ms{} on average, with a rise time of about 0.5\,s after each step change. The 0.5\rads{} turn reaches 0.46\rads{} while forward speed dips to 0.27\ms. Lateral walking overshoots: against 0.2\ms{} the robot averages 0.26\ms, peaking near 0.38\ms, and lateral velocity oscillates by about $\pm0.1$\ms{} at the stride frequency in every segment. In both stand-still segments the robot comes to rest with both feet down (\cref{fig:gait}). \Cref{fig:xy} shows the torso paths.

\begin{table}[!htbp]
\centering\small
\caption{Command-course tracking per segment (first 1\,s of each segment excluded). Units: m/s for $v^x$, $v^y$; rad/s for $\omega^z$.}
\label{tab:course}
\begin{tabular}{llll}
\toprule
Segment & Command $(v^x, v^y, \omega^z)$ & Mean measured & RMS error \\
\midrule
Stand, 0--2\,s & $(0, 0, 0)$ & $(-0.007, -0.009, 0.002)$ & $(0.018, 0.034, 0.018)$ \\
Forward, 2--6\,s & $(0.5, 0, 0)$ & $(0.516, -0.015, -0.032)$ & $(0.041, 0.076, 0.080)$ \\
Turn, 6--9\,s & $(0.3, 0, 0.5)$ & $(0.272, -0.087, 0.460)$ & $(0.053, 0.116, 0.150)$ \\
Lateral, 9--12\,s & $(0, 0.2, 0)$ & $(-0.022, 0.255, 0.000)$ & $(0.044, 0.119, 0.128)$ \\
Backward, 12--15\,s & $(-0.25, 0, 0)$ & $(-0.274, -0.023, -0.007)$ & $(0.045, 0.055, 0.032)$ \\
Stand, 15--18\,s & $(0, 0, 0)$ & $(0.003, 0.006, 0.018)$ & $(0.030, 0.032, 0.034)$ \\
\bottomrule
\end{tabular}
\end{table}

\subsection{Gait}
\begin{figure}[!htbp]
\centering
\includegraphics[width=0.85\textwidth]{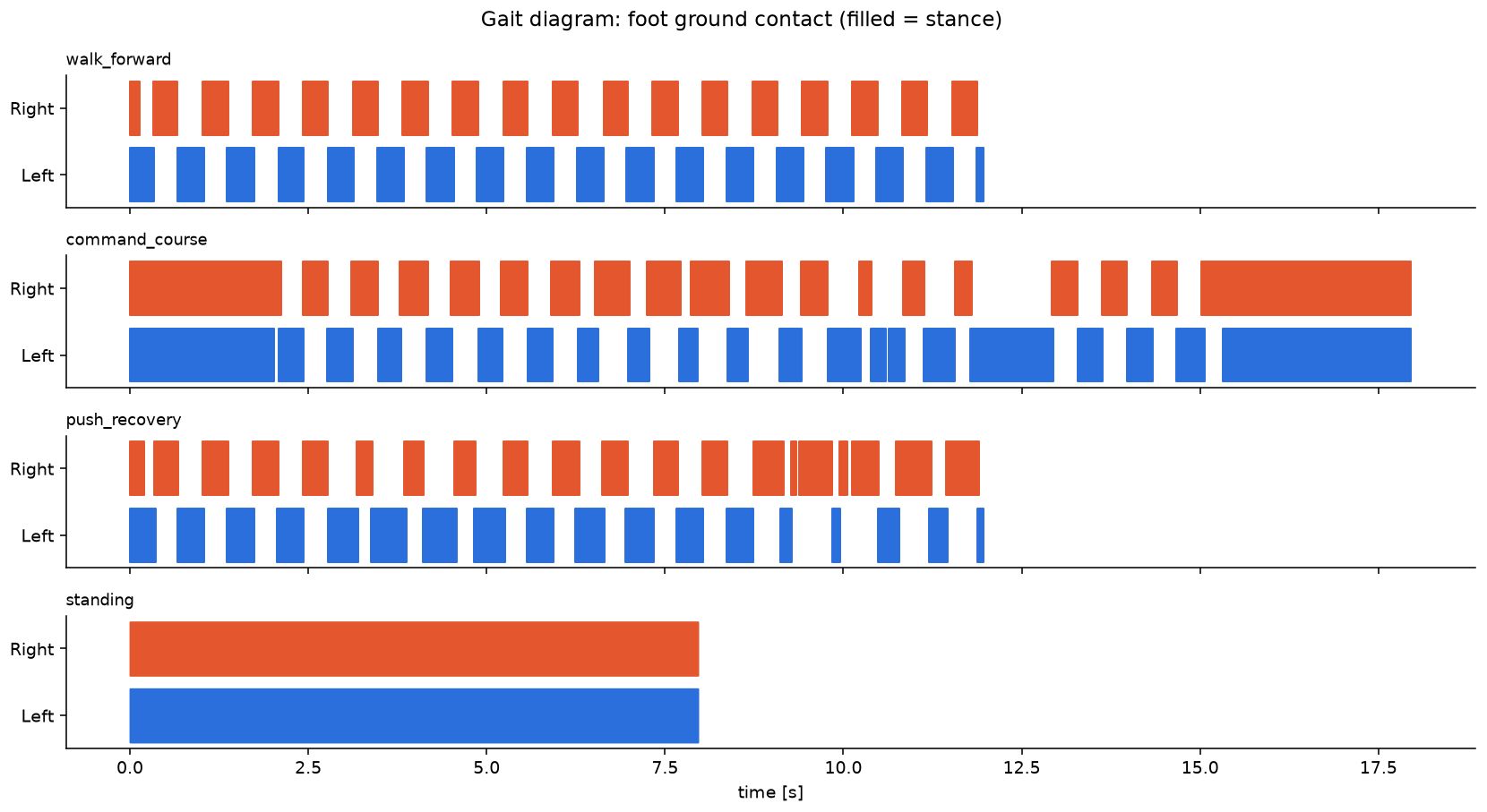}
\caption{Foot-contact diagram for all scenarios; filled bars are stance.}
\label{fig:gait}
\end{figure}

\begin{figure}[!htbp]
\centering
\includegraphics[width=0.8\textwidth]{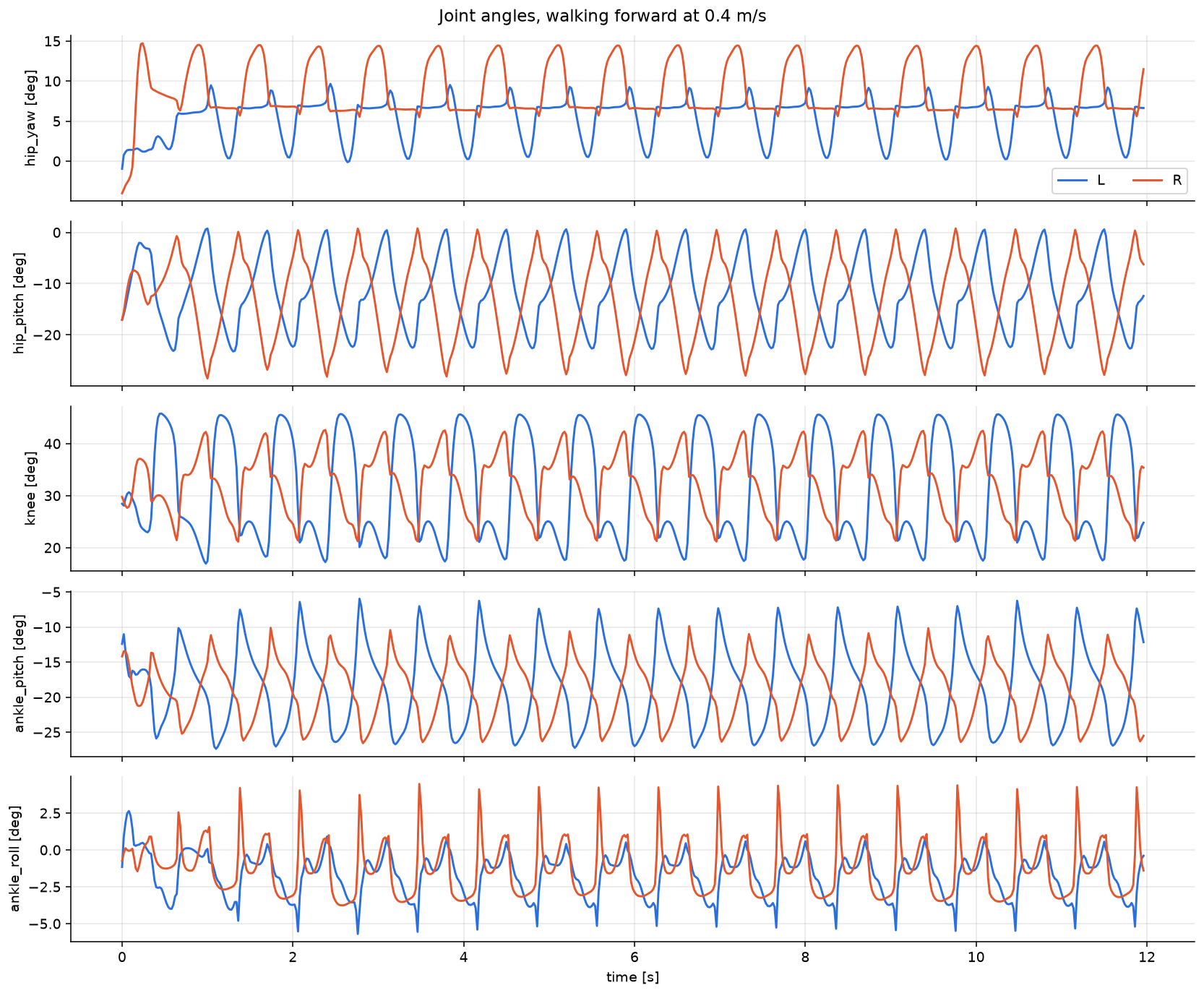}
\caption{Joint angles of both legs, walking forward at 0.4\ms.}
\label{fig:joints}
\end{figure}

While walking at 0.4\ms{} the policy steps with a 0.700\,s stride (2.86 steps per second), matching the 0.7\,s gait clock exactly, with duty factors of 0.57 (left) and 0.55 (right), 12\,\% double support and no flight phase (\cref{fig:gait}). Stride length is therefore about 0.28\,m, a step of 0.14\,m. The joint trajectories (\cref{fig:joints}) are periodic. Over the steady part of the walk ($t>4$\,s), knee flexion spans 17--46$^\circ$ on the left and 21--43$^\circ$ on the right, hip pitch $-23$ to $1^\circ$ and $-28$ to $1^\circ$, and ankle pitch $-27$ to $-6^\circ$ and $-26$ to $-10^\circ$. Ankle roll stays within $-6$ to $4^\circ$.

\begin{figure}[!htbp]
\centering
\includegraphics[width=0.95\textwidth]{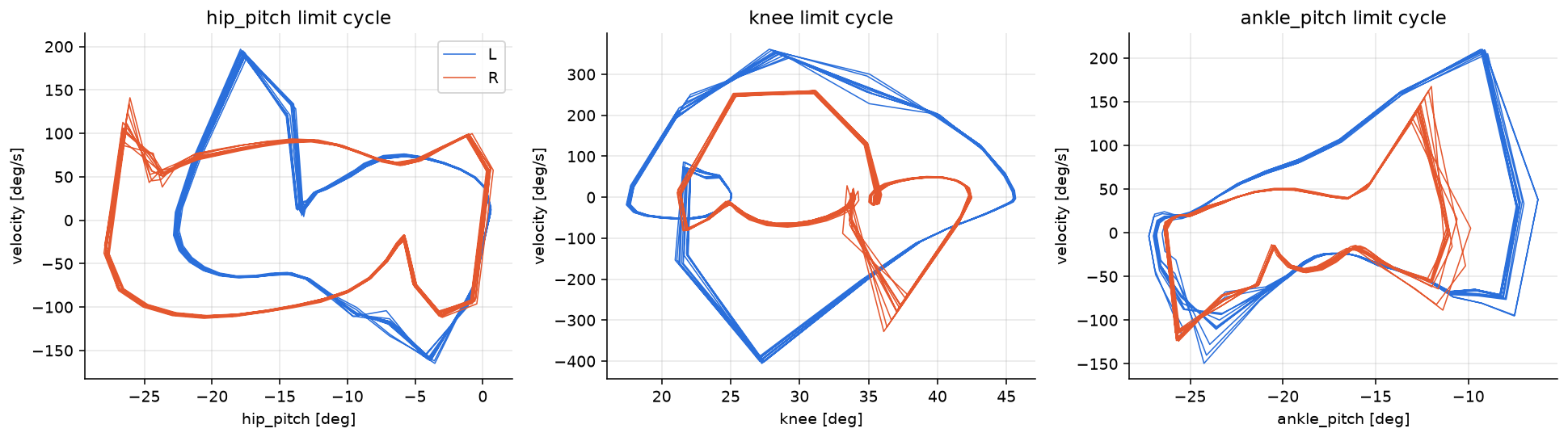}
\caption{Angle--velocity portraits of hip pitch, knee and ankle pitch over the last two-thirds of the forward walk.}
\label{fig:phase}
\end{figure}

\begin{figure}[!htbp]
\centering
\includegraphics[width=1.0\textwidth]{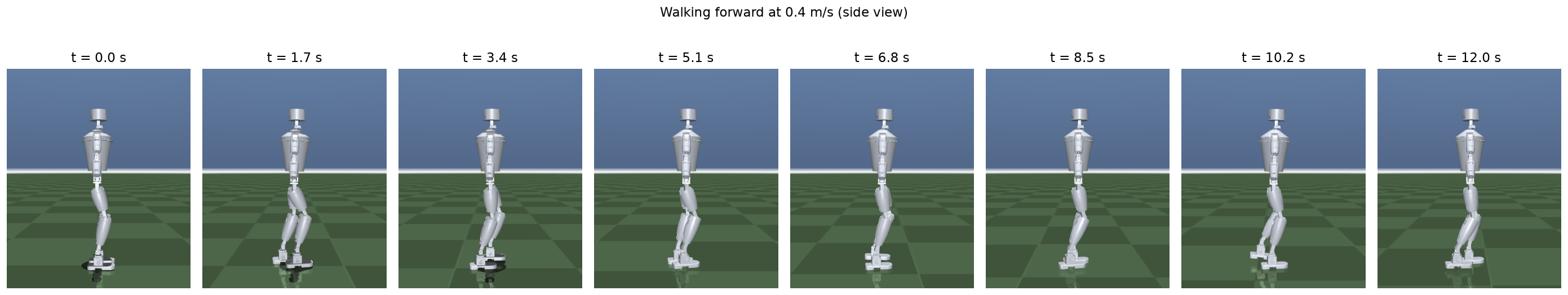}
\caption{Side-view frames of walking forward at 0.4\ms.}
\label{fig:film}
\end{figure}

The gait is clearly asymmetric. The phase portraits (\cref{fig:phase}) settle onto closed, repeatable limit cycles, but the left knee and ankle cycles are larger and faster than the right (left knee velocities reach $-400^\circ$/s against about $-300^\circ$/s on the right). Both hip-yaw joints hold a positive offset, 0--9$^\circ$ on the left and 5--15$^\circ$ on the right, instead of staying at zero. \Cref{fig:film} shows the walk as side-view frames.

\subsection{Actuator effort}
\begin{figure}[!htbp]
\centering
\includegraphics[width=0.85\textwidth]{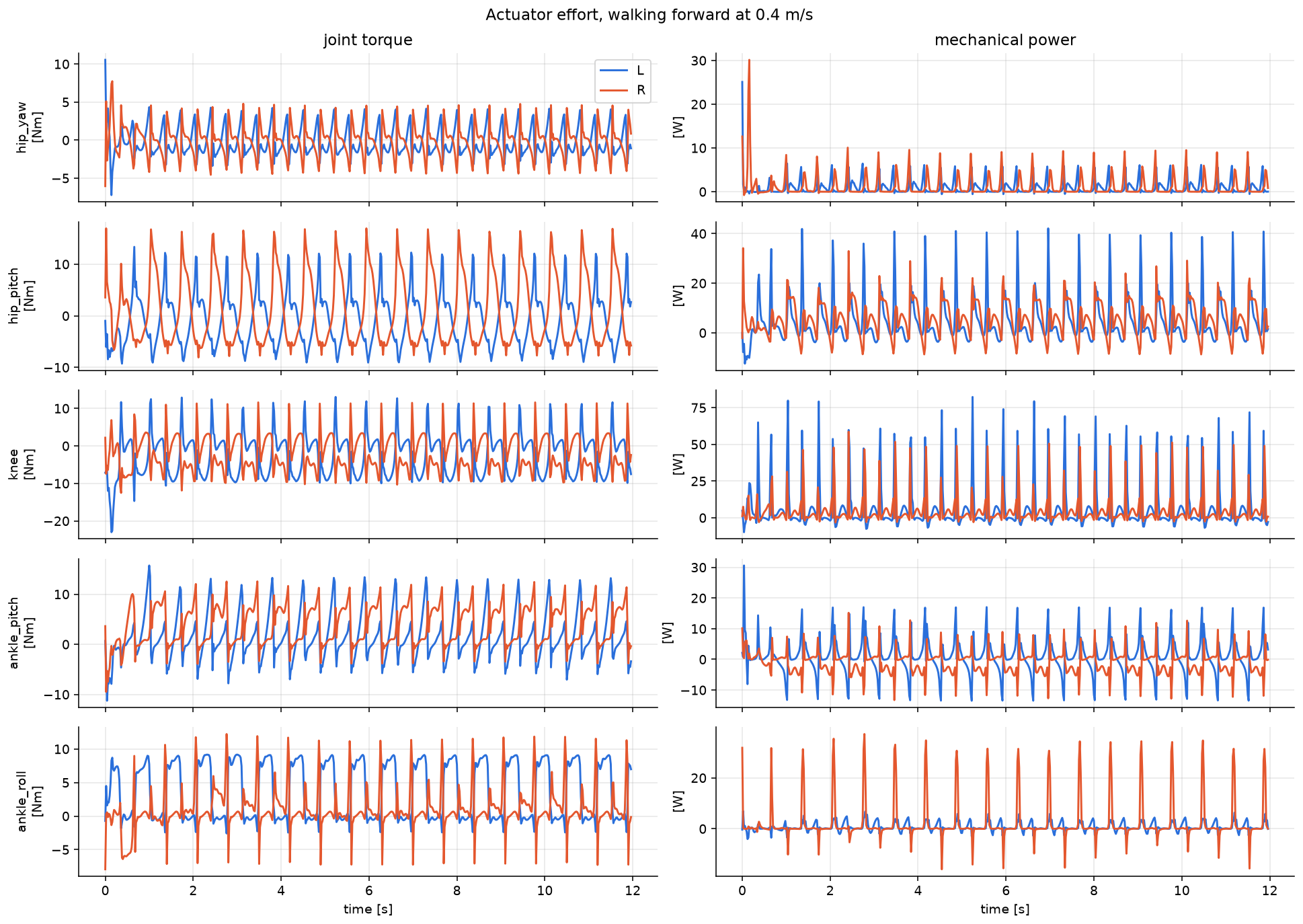}
\caption{Joint torque (left) and mechanical power (right), walking forward at 0.4\ms.}
\label{fig:torque}
\end{figure}

Effort is modest relative to the assumed limits (\cref{fig:torque}). While walking, the peak torques are 23.0\Nm{} at the left knee, 16.9\Nm{} at the right hip pitch and 15.7\Nm{} at the left ankle pitch, all well under the 60\Nm{} and 40\Nm{} limits. Peak mechanical power is 82\,W at the left knee; summed over all joints, mean absolute power is 40\,W. The mechanical cost of transport of the forward walk is 0.54. The highest torque in any scenario is 32.3\Nm, during the lateral and backward parts of the command course. These figures set a first specification for PaiByTwo's in-house actuators: about 35\Nm{} peak torque and 80--100\,W peak power at the knee, with margin to be added for real losses.

\subsection{Stability and push recovery}
\begin{figure}[!htbp]
\centering
\includegraphics[width=0.88\textwidth]{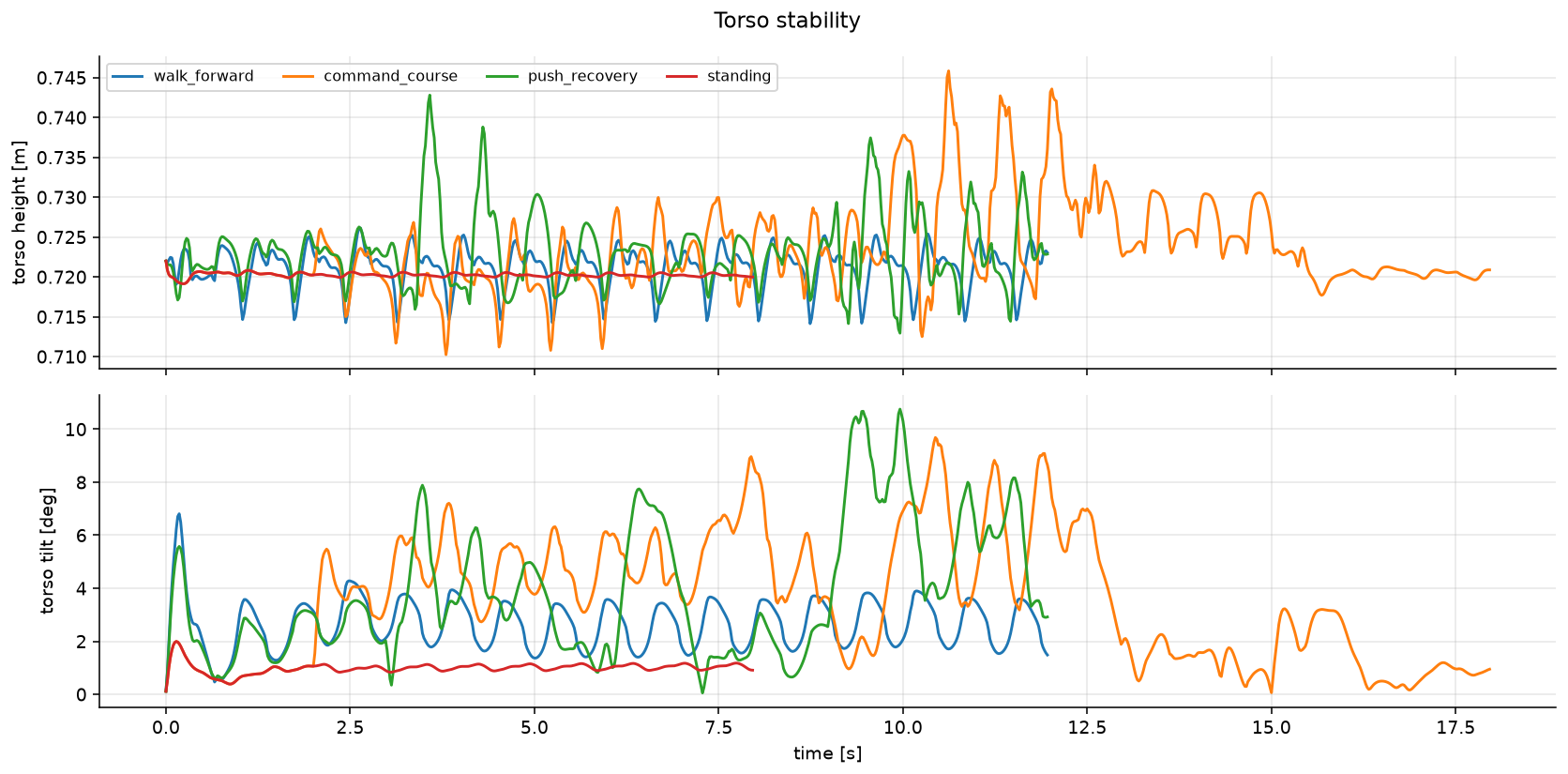}
\caption{Torso height and tilt for all four scenarios.}
\label{fig:height}
\end{figure}

\begin{figure}[!htbp]
\centering
\includegraphics[width=0.8\textwidth]{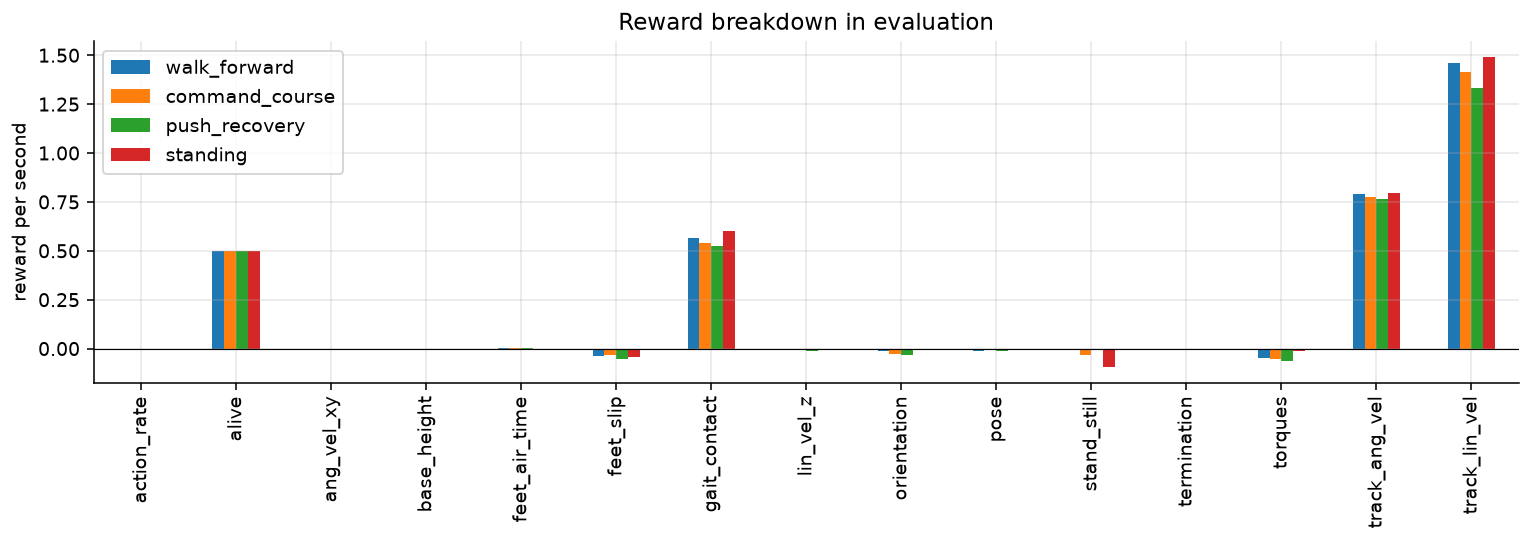}
\caption{Reward per second, by term, in each evaluation scenario.}
\label{fig:breakdown}
\end{figure}

\begin{figure}[!htbp]
\centering
\includegraphics[width=0.95\textwidth]{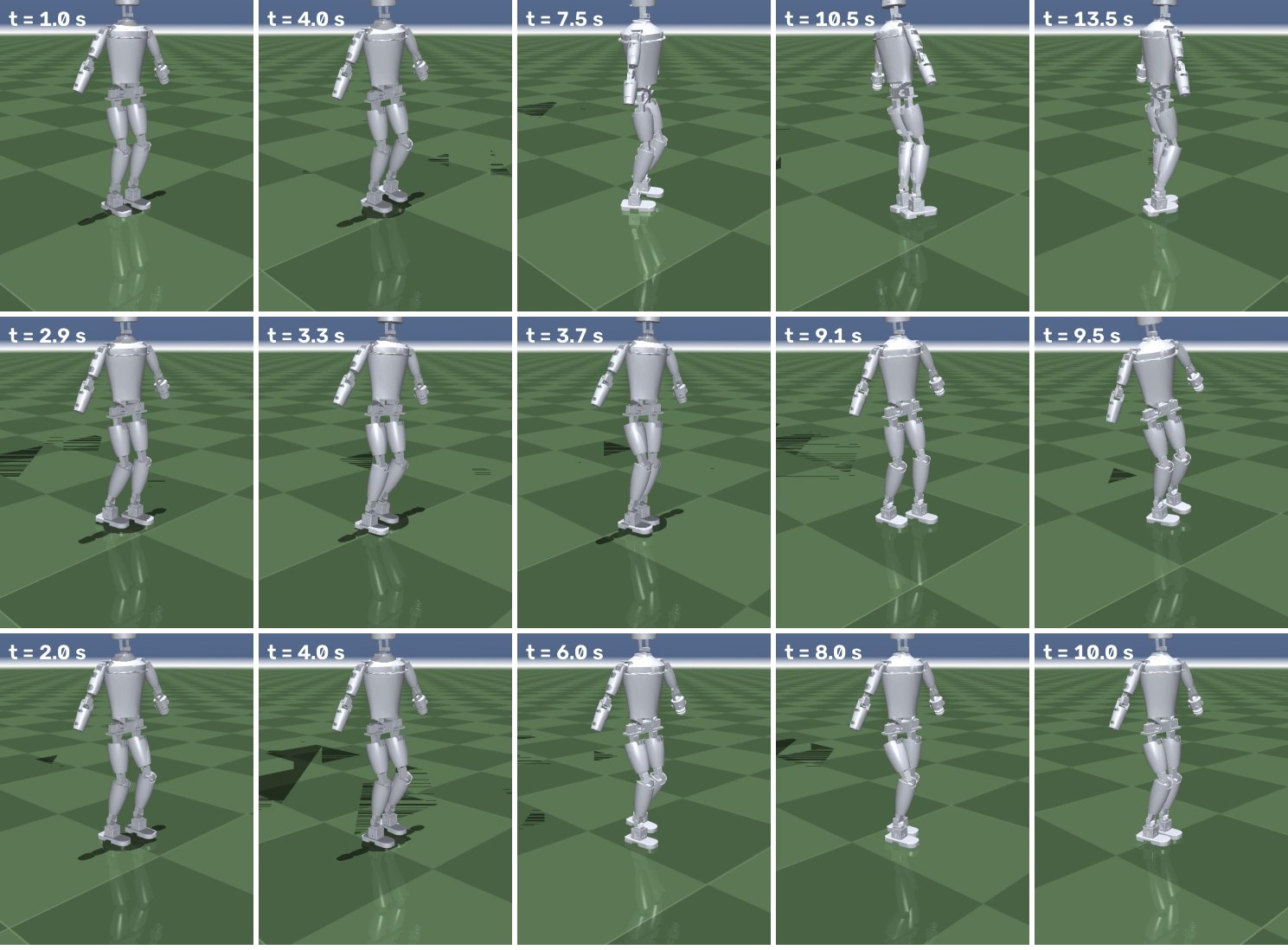}
\caption{Frames from the evaluation videos. Top: command course (stand, forward, turn, lateral, backward). Middle: push recovery around the pushes at 3\,s and 9\,s. Bottom: forward walk, tracking camera.}
\label{fig:stills}
\end{figure}

The torso stays level while walking (\cref{fig:height}). Its height varies by only 12\,mm (0.714--0.726\,m) and its tilt oscillates between about 1.5$^\circ$ and 4$^\circ$ with each step; the command course raises tilt to about 9.6$^\circ$ during lateral stepping. In the push-recovery scenario the robot stays upright through all three impulses (\cref{fig:stills}), with tilt peaking at about 10.7$^\circ$ and torso height never below 0.713\,m:
\begin{itemize}
  \item \textbf{Leftward push} ($+0.5$\ms{} at 3\,s): lateral velocity peaks at 0.44\ms; both velocities return within 0.1\ms{} of the command 1.38\,s later.
  \item \textbf{Backward push} ($-0.5$\ms{} at 6\,s): forward velocity drops to $-0.15$\ms{} and recovers within 0.78\,s.
  \item \textbf{Rightward push} ($-0.5$\ms{} at 9\,s): lateral velocity peaks at $-0.52$\ms. Forward speed recovers at once, but a lateral drift of $-0.1$ to $-0.15$\ms{} persists for the remaining 3\,s, and the torso ends 0.24\,m to the right of its path. The gait diagram shows a lengthened right stance and shortened left steps after this push.
\end{itemize}
Standing still, the policy keeps both feet down for the full 8\,s without shuffling, holds the torso at 0.720\,m with tilt near 1$^\circ$, and drifts only 2\,cm. \Cref{fig:breakdown} breaks the reward down by scenario.

\subsection{Videos}
Five videos accompany the paper as supplementary material, rendered in real time (50\,fps) with the CAD meshes:
\begin{enumerate}
  \item \texttt{walk\_forward\_track.mp4}: forward walk at 0.4\ms, tracking camera;
  \item \texttt{walk\_forward\_side\_front.mp4}: the same walk, side and front views together;
  \item \texttt{command\_course.mp4}: stand, walk, turn, side-step, walk backward, stand;
  \item \texttt{push\_recovery.mp4}: walking at 0.3\ms{} with three velocity impulses;
  \item \texttt{standing.mp4}: standing with a zero command.
\end{enumerate}

\section{Discussion}
\label{sec:discussion}

The main result is that a walking policy can be obtained from a bare mechanical STL in one GPU session of about ten minutes, without hand-writing a robot description. Two design choices made this practical: contact limited to eight sole spheres, which keeps MJX fast, and a gait-clock contact reward, which gives an alternating gait early in training without a reference motion. The learned stride period matches the clock to within 3\,ms in every walking scenario.

\subsection{Walking without hip roll}
This robot has hip yaw and hip pitch only, so it cannot abduct its legs; lateral balance must come from the ankle-roll joints and from where the feet land. The learned gait uses little ankle roll ($-6$ to $4^\circ$) and instead places its feet step by step, which shows as a $\pm0.1$\ms{} lateral sway of the torso at the stride frequency.

The missing hip roll also helps explain the gait's main defects, all of them lateral or rotational. Both hip-yaw joints settle at a positive offset, the left and right limit cycles differ in size, and the forward walk drifts 0.44\,m to the left over 4.85\,m, a heading error of about $5^\circ$. The policy tracks yaw rate rather than heading, so a small bias in yaw accumulates with nothing to correct it. Recovery is also asymmetric: a leftward push is absorbed in 1.4\,s, while a rightward push of the same size leaves a lingering drift. Lateral command tracking is the weakest axis (0.26\ms{} against 0.2\ms). These effects are likely to shrink with a symmetry term in the reward or mirrored data augmentation, a larger hip-yaw posture weight, and heading rather than yaw-rate commands.

\subsection{Limitations}
\begin{enumerate}
  \item \textbf{Assumed mass properties.} Link masses are estimates and inertias come from convex hulls with uniform density.
  \item \textbf{Assumed actuators.} Servos are ideal PD loops with symmetric torque limits; real servos have speed-dependent limits, backlash, deadband, latency and thermal derating.
  \item \textbf{Limited randomisation.} Only pushes, sensor noise and initial state are randomised.
  \item \textbf{Flat ground and simplified contact.} Agricultural fields have soft soil, slopes and furrows; four spheres per foot do not capture edge contact.
  \item \textbf{One seed, simulation only.} Results come from a single training run, and no hardware experiments have yet been run.
\end{enumerate}

\subsection{Deployment on the Jetson Orin}
The exported NumPy policy reproduces the JAX policy to within $6\times10^{-8}$ per action, and its 41-input, three-layer network needs well under a millisecond per call on an embedded CPU. A 50\,Hz deployment loop reads the IMU and the ten joint encoders, builds the 41-dimensional observation in exactly the training order and scaling, calls the policy, sends the clipped joint targets to the servos and advances the gait phase by $0.02/0.7$. The servo position gains should approximate the simulated $k_p$, and a gantry or harness is advisable for first trials. For hardware transfer we expect, in order of importance: weighing each link and updating the model; measuring the servos' torque--speed curve and latency~\cite{hwangbo2019}; randomising friction, mass, centre of mass, motor strength and latency~\cite{tobin2017,peng2018}; and training on rough and sloped terrain.

\section{Conclusion}

We turned a single-file CAD assembly of the PaiByTwo biped into a MuJoCo model with five actuated joints per leg, and trained a velocity-commanded walking policy with PPO on one H100 GPU in 10.4 minutes. In simulation, the policy walks at 0.41\ms{} with a 0.70\,s stride and 23\Nm{} peak torque, follows forward, turning, lateral and backward commands, and stays upright through 0.5\ms{} pushes from three directions. Its main weakness is lateral and rotational asymmetry, which we attribute partly to the lack of hip roll. Future work will replace assumed masses and actuator parameters with measurements from PaiByTwo's in-house servos, add dynamics randomisation and an actuator model, train on terrain that represents crop rows, compare against a ZMP preview-control baseline on the same model, and run hardware trials, first in a harness and then in the field.


\end{document}